%% file: main.tex
\pdfoutput=1
\documentclass[10pt,twocolumn,letterpaper]{article}

\usepackage[pagenumbers]{cvpr}

\input{preamble}

\definecolor{cvprblue}{rgb}{0.21,0.49,0.74}
\usepackage[pagebackref,breaklinks,colorlinks,allcolors=cvprblue]{hyperref}

\def\paperID{*****} %
\def\confName{CVPR}
\def\confYear{2027}

\title{Hearing Where It Is Seen: Training-free Joint Generation of\\360\textdegree{} Video and Object-level Spatial Audio for Virtual Reality}

\author{Minjae Kim \qquad Sanghyun Seo\thanks{Corresponding author.}\\
Chung-Ang University\\
Anseong, Republic of Korea\\
{\tt\small minjae1107m@cau.ac.kr \quad sanghyun@cau.ac.kr}}

\newcommand{\suppstats}{\cref{sec:supp_stats}}  %
\begin{document}
\twocolumn[{%
\renewcommand\twocolumn[1][]{#1}%
\maketitle
\begin{center}
  \centering
  \includegraphics[width=\textwidth]{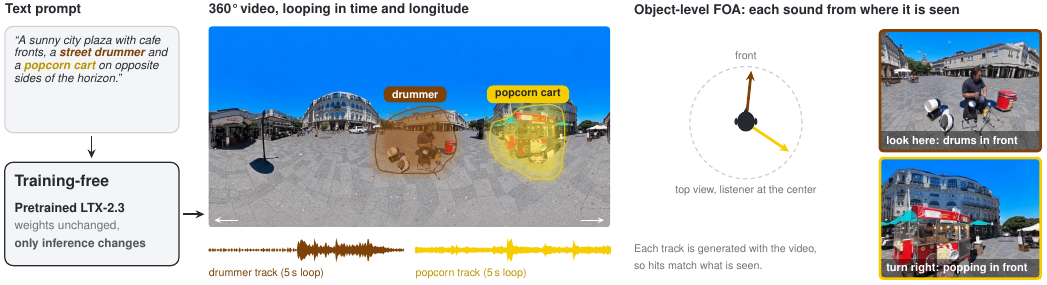}
  \captionof{figure}{From a text prompt (abridged), \ours generates a looping 360\textdegree{} video and object-level FOA with one pretrained audio-video model. The model's own attention locates each sounding object on the sphere, and each object's sound is rendered from the direction where it is seen.}
  \label{fig:teaser}
\end{center}
\vspace{1em}
}]
{\renewcommand{\thefootnote}{\fnsymbol{footnote}}\footnotetext[1]{Corresponding author.}}
\input{sec/0-abstract}
\input{sec/1-intro}
\input{sec/2-related}
\input{sec/3-method}
\input{sec/4-experiments}
\input{sec/5-conclusion}
{
    \small
    \bibliographystyle{ieeenat_fullname}
    \bibliography{bibstrings_full,main}
}

\clearpage
\appendix
\twocolumn[{\centering\Large\textbf{Appendix}\par\vspace{1.0em}}]
\input{sec/X-suppl}

\end{document}

%% file: preamble.tex
\usepackage{xspace}
\usepackage{amsmath,amssymb}
\usepackage{booktabs}
\usepackage{multirow}
\usepackage{pifont}
\newcommand{\ours}{OmniEnv360\xspace}
\newcommand{\cmark}{\ding{51}}
\newcommand{\xmark}{\ding{55}}

%% file: sec/0-abstract.tex
\begin{abstract}
The increasing demand for immersive VR environments has heightened the need for 360\textdegree{} video in which every sound comes from where, and when, its source is seen.
However, 360\textdegree{} video generators produce no audio or only non-spatial audio, video-to-ambisonics methods require an existing video and paired training data, and training-free cascades rely on external segmenters and video-to-audio models that estimate the location and timing of each sound apart from the generation.
In this work, we propose \ours, a training-free method that generates a looping 360\textdegree{} video together with object-level first-order ambisonics (FOA) from text with a single pretrained joint audio-video diffusion model (LTX-2.3).
Our key observation is that, for generated content, the generator itself knows where and when each object sounds.
Specifically, we read the video-to-text attention of the model and aggregate it on the sphere, obtaining masks of the sounding objects without a detector.
We then introduce in-generation object audio branches, in which the audio of each object attends through video-to-audio attention only to its own video tokens, so that every track follows the timing of its object while the video stays bit-identical; each track is encoded into FOA toward the direction where its object is seen.
Additionally, we extend the latent shift of Mobius to both stages and to audio with a common physical time, and make every other module whose receptive field crosses the loop boundary periodic as well, so that the video and the FOA loop with the same 5-second period.
Extensive experiments demonstrate that our masks locate sounding objects with 42\% lower error than a segmenter, and that our FOA lowers the direction error of OmniAudio by 41\% and its audio-video desynchronization by 35\%, and the desynchronization of a segmenter-based cascade by 21\%, offering a training-free solution for immersive audio-visual scene creation.
\end{abstract}

%% file: sec/1-intro.tex
\section{Introduction}
\label{sec:intro}

\begin{figure*}[t]
  \centering
  \includegraphics[width=\textwidth]{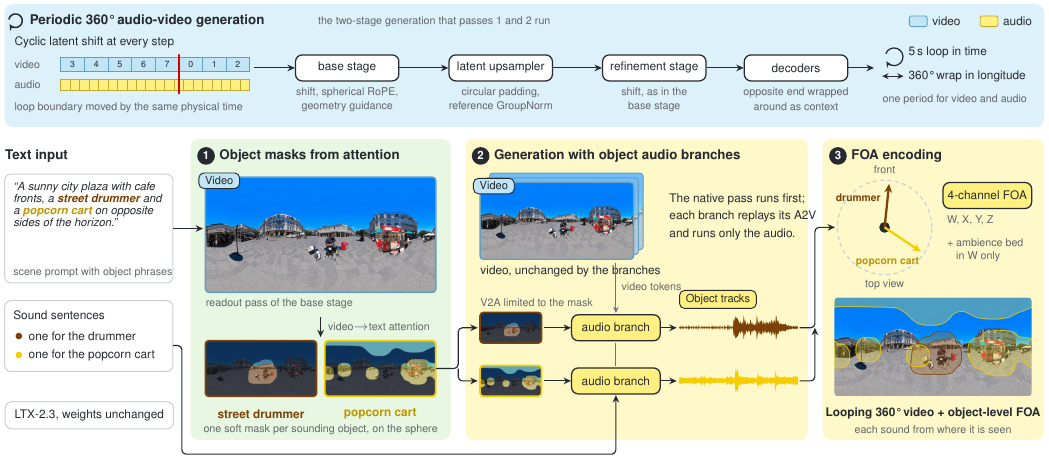}
  \caption{\textbf{Overview of \ours.} \emph{Top:} every pass runs the same two-stage generation, made periodic by a cyclic latent shift that moves video and audio by the same physical time, a circularly padded upsampler with reference GroupNorm, and decoders that wrap the clip around. (1) A readout pass of the base stage reads, on the sphere, how the video tokens attend to the words of the sounding objects and aggregates the maps into object masks. (2) The full two-stage generation runs with one audio branch per object: each branch replays the native audio-to-video outputs, so the video is bit-identical, and restricts video-to-audio attention to its object's mask. (3) Each object track is encoded into FOA toward the direction of its mask. Video and audio loop with the same 5\,s period.}
  \label{fig:pipeline}
\end{figure*}

Immersive virtual reality (VR) applications, from content production and virtual tourism to VR-based healthcare~\cite{slater2016enhancing,tussyadiah2018virtual,freeman2017virtual}, need environments in which the viewer feels present.
Such an environment must satisfy three requirements.
First, it must cover the \emph{full sphere}, so that the viewer can look in any direction.
Second, each sound must come from \emph{where and when its source is seen}: spatialized sound raises the sense of presence~\cite{hendrix1996sense}, while a large mismatch, such as a hammer heard from the wrong direction or a beat after it strikes, degrades the experience~\cite{kim2022studying}.
Third, it must \emph{persist}: unlike a clip, an environment plays for as long as the viewer stays, so both the panorama and its soundscape must loop without a visible or audible seam.
Producing environments that meet all three remains expensive.
Realistic scenes must be captured on site with a 360\textdegree{} camera and an ambisonic microphone, with limited control over the weather, the time of day, or what appears in view, and then edited into a seamless loop.
Fantasy scenes must be modeled and sound-designed by hand in game engines, which requires significant time and expertise.
Generative models could avoid both costs by synthesizing such environments directly from text.

Few, if any, existing methods satisfy all three requirements (\cref{tab:properties}).
Recent 360\textdegree{} video generators, which either fine-tune video backbones on panoramic data~\cite{wang2024_360dvd,xia2025panowan} or adapt pretrained models without training~\cite{liu2025dynamicscaler,spherope2026}, produce no audio or only non-spatial audio.
On the audio side, methods that generate first-order ambisonics (FOA), which encodes the sound field around the listener in four channels that can be rotated with the head, require an existing video as input and thus cannot create a scene from text alone; they also rely on scarce paired video--FOA data for training~\cite{liu2025omniaudio,kim2025visage,swansphere2026}.
Training-free alternatives chain external models~\cite{omnidream2026,audibleworld2026}: a segmenter decides \emph{where} an object is, a separate video-to-audio model decides \emph{when} it sounds, and a renderer places the result.
Off-the-shelf segmenters, trained on perspective images, perform poorly on equirectangular projection (ERP) frames, which stretch toward the poles and wrap around at the left and right edges~\cite{zhang2022bending,zheng2024ops}, and adapting them requires panoramic training~\cite{zhong2025omnisam,zhang2024goodsam}.
A separate model also estimates the timing from the finished video, so the sound need not follow the motion that causes it (\cref{sec:exp_audio}), and audio added afterwards does not share the video's loop.

We present \ours, a training-free method that turns a pretrained joint audio-video model (LTX-2.3~\cite{hacohen2026ltx2}) into a generator of looping 360\textdegree{} environments with object-level ambisonics from text (\cref{fig:teaser}).
It builds on the observation that, for generated content, the generator itself answers both \emph{where} and \emph{when} an object sounds.

Our key contributions are:
\begin{itemize}
  \item \textbf{Localization from the generator's own attention.}
  The video tokens rendered for an object attend to the words of its name, so aggregating this attention on the sphere yields a mask of that object with no external detector or 360\textdegree{} training, lowering the median error from 34.7\textdegree{} to 15.4\textdegree{} against tiled Grounded-SAM2.
  \item \textbf{In-generation object audio branches.}
  One audio branch per object restricts video-to-audio (V2A) attention to its object's mask and replays the native audio-to-video outputs, so the video stays bit-identical.
  V2A gives each track the timing of the video on scenes with visible impacts, and the mask decides whose sound it carries.
  \item \textbf{A training-free looping system.}
  We extend the latent shift of Mobius~\cite{bi2025mobius} to both stages and to audio with a common physical time.
  The shift makes only the denoiser periodic, so we also make the latent upsampler, with its native normalization statistics, and both decoders periodic.
  As a result, the ERP video and the FOA mix, encoded toward each object's direction, loop with the same period.
\end{itemize}

\begin{table}[t]
  \centering
  \setlength{\tabcolsep}{2.2pt}
  \footnotesize
  \resizebox{\linewidth}{!}{%
  \begin{tabular}{@{}lccccccc@{}}
    \toprule
    Method & Text & 360\textdegree{} & Loop & Audio & Ambisonics & No train & One model \\
    \midrule
    360DVD~\cite{wang2024_360dvd}, PanoWan~\cite{xia2025panowan} & \cmark & \cmark & \xmark & \xmark & \xmark & \xmark & \xmark \\
    DynamicScaler~\cite{liu2025dynamicscaler} & \cmark & \cmark & \cmark & \xmark & \xmark & \cmark & \xmark \\
    SpheRoPE~\cite{spherope2026} & \cmark & \cmark & \xmark & \cmark & \xmark & \cmark & \cmark \\
    Mobius~\cite{bi2025mobius} & \cmark & \xmark & \cmark & \xmark & \xmark & \cmark & \xmark \\
    OmniAudio~\cite{liu2025omniaudio}, ViSAGe~\cite{kim2025visage} & \xmark & \xmark & \xmark & \cmark & \cmark & \xmark & \xmark \\
    OmniDream~\cite{omnidream2026} & \xmark & \cmark & \xmark & \cmark & \cmark & \cmark & \xmark \\
    Audible World~\cite{audibleworld2026} & \cmark & \cmark & \xmark & \cmark & \xmark & \cmark & \xmark \\
    Soundwich~\cite{ning2026soundwich} & \cmark & \xmark & \xmark & \cmark & \xmark & \cmark & \cmark \\
    \midrule
    \textbf{\ours (ours)} & \cmark & \cmark & \cmark & \cmark & \cmark & \cmark & \cmark \\
    \bottomrule
  \end{tabular}}
  \caption{Properties of related methods. \emph{360\textdegree{}}: generates panoramic content. \emph{Ambisonics}: generates FOA. \emph{One model}: video and audio from a single generative model.}
  \label{tab:properties}
\end{table}

%% file: sec/2-related.tex
\section{Related Work}
\label{sec:related}

\paragraph{Diffusion models.}
Diffusion~\cite{ho2020denoising,song2021score} and flow-matching~\cite{lipman2023flow} models reached high resolution through latent spaces~\cite{rombach2022high} and transformers over latent patches~\cite{peebles2023scalable}.
Video models followed the same path, from image U-Nets with temporal layers~\cite{ho2022video,blattmann2023align,chen2024videocrafter2} to spatio-temporal transformers~\cite{yang2025cogvideox,kong2024hunyuanvideo,wan2025wan}.
We adopt LTX-2.3~\cite{hacohen2026ltx2}, a two-stage transformer that denoises audio and video jointly.
Following training-free methods that edit or ground image generation through the cross-attention between text and image tokens~\cite{hertz2023p2p,tang2023daam} or locate textual concepts with the attention layers of diffusion transformers~\cite{helbling2025conceptattention}, we read the video-to-text attention of LTX-2.3 to localize the sounding objects of its own output.
Unlike these single-modality methods, we aggregate this attention on the sphere and also restrict the video-to-audio attention to each object's mask, which yields one track per object while the video stays unchanged.

\paragraph{360\textdegree{} panoramic video generation.}
A 360\textdegree{} video is usually stored in ERP, whose left and right edges must join and whose poles are heavily stretched, so models trained on perspective videos do not produce valid panoramas directly.
One line of work therefore fine-tunes video backbones on panoramic data~\cite{wang2024_360dvd,xia2025panowan} or lifts perspective videos to 360\textdegree{}~\cite{wu2026360anything,li2026cubecomposer}.
In contrast, training-free methods adapt pretrained models to the sphere: DynamicScaler~\cite{liu2025dynamicscaler} shifts denoising windows across longitude and time, SphereDiff~\cite{park2026spherediff} denoises a spherical latent representation instead of an ERP latent, and SpheRoPE~\cite{spherope2026} introduces a spherical rotary position embedding and a geometry-aware guidance for LTX-2.3, producing 360\textdegree{} video with audio.
Following SpheRoPE for the panorama, we add object-level FOA, which these methods lack.

\paragraph{Looping video generation.}
A generated clip has a distinct first and last frame, so playing it repeatedly causes a visible jump at the boundary.
A looping video removes this seam by letting its last frame flow into its first, so that a short clip can play indefinitely.
Mobius~\cite{bi2025mobius} generates such videos without training by shifting the latent along time at every denoising step, so that the seam does not stay at one position, in a single-stage video-only model.
Loopy~\cite{dong2026loopy} anchors the shift in the position embedding and trains a LoRA.
DynamicScaler~\cite{liu2025dynamicscaler} loops 360\textdegree{} panoramas in both longitude and time with an offset-shifting denoiser and a two-stage refinement.
Following Mobius, we shift the latent but, unlike these video-only methods, loop the video and its FOA with one period across both stages.

\paragraph{Audio and ambisonics generation.}
Text-to-audio models generate effects and music from a sentence~\cite{liu2023audioldm,huang2023makeanaudio,evans2024fast}, and video-to-audio models add sound synchronized to a given video~\cite{luo2023difffoley,cheng2025mmaudio}, but neither generates spatial audio.
FOA has been learned from 360\textdegree{} video and paired recordings~\cite{morgado2018spatial,liu2025omniaudio,kim2025visage,luo2026dynfoa}, recently also in a streaming form conditioned on panoramic video and text~\cite{swansphere2026}; all of them require an existing video as input and paired training data.
StereoBind~\cite{chen2026stereobind} trains a joint video-audio generator with motion tracks on a stereo dataset, which gives two channels for perspective video rather than ambisonics for the sphere.
Recent systems avoid paired data by composing external models.
SonoWorld~\cite{jin2026sonoworld} outpaints a single image into a 360\textdegree{} panorama, lifts it into a 3D scene and renders ambisonics for sound anchors placed with language guidance.
OmniDream~\cite{omnidream2026} turns a monocular video into a 360\textdegree{} video with per-object FOA using a vision-language model (VLM), SAM2 and MMAudio.
Audible World Models~\cite{audibleworld2026} likewise locate sources with a VLM and SAM2, but render binaural audio for perspective views rather than FOA for the full sphere.
Following them, we encode each object's sound toward its direction; unlike them, \ours obtains both the location and the sound of each source inside one model's generation, from text alone.

\paragraph{Per-source audio in joint generation.}
Concurrent work makes joint audio-video generators emit one track per source.
Soundwich~\cite{ning2026soundwich} is training-free: it generates separate audio stems coupled to a shared video, segments the entities of the generated video, and restricts the attention between each stem and the video to its entity while video and stems are re-noised and refined together.
SepGen~\cite{dahan2026sepgen} trains LoRA adapters on the audio stream of LTX-2, so that one sampling run emits the mix and one waveform per captioned source, and OmniNFT~\cite{zhang2026omninft} fine-tunes LTX-2 with reinforcement learning, weighting the regions that matter for audio-video synchronization.
Like Soundwich, our object branches restrict the cross-modal attention of each track to a region of the video.
Unlike it, \ours takes the masks from the generator's own video-to-text attention rather than from a segmenter, replays the native audio-to-video outputs so that the video stays bit-identical rather than being refined again, and targets a looping 360\textdegree{} video whose tracks are encoded into FOA toward the directions of their masks; these methods output per-source tracks for perspective video without a direction.

%% file: sec/3-method.tex
\section{Method}
\label{sec:method}

\ours keeps the weights of LTX-2.3 unchanged and changes only how the model is run, in three parts (\cref{fig:pipeline}).
First, the two-stage generation is made periodic, so that the 360\textdegree{} video and its audio loop with one period (\cref{sec:video}).
Second, a readout pass of the base stage reads the attention of the generator and turns it into one mask per sounding object (\cref{sec:localize}).
Third, the generation runs with one audio branch per object, and each track is encoded into FOA toward the direction of its mask (\cref{sec:branches}).

\subsection{Preliminaries}
\label{sec:prelim}

\paragraph{Joint audio-video diffusion.}
LTX-2.3~\cite{hacohen2026ltx2} is a 22B-parameter dual-stream diffusion transformer with a Gemma~3 text encoder.
Video and audio tokens are processed in two streams of 48 blocks.
In every block each stream applies self-attention, cross-attention to its own text embedding, and bidirectional cross-modal attention: audio-to-video (A2V), in which video queries read audio keys and values, and video-to-audio (V2A), in which audio queries read video tokens.
We use the official guided two-stage pipeline of LTX-2.3: a \emph{base stage} denoises a half-resolution latent with guidance, a latent upsampler doubles its spatial resolution, and a \emph{refinement stage} denoises it again from an intermediate noise level with a distilled LoRA.

\begin{figure*}[t]
  \centering
  \includegraphics[width=\textwidth]{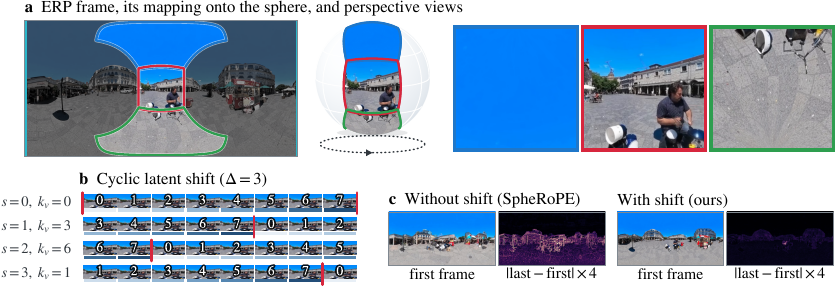}
  \caption{\textbf{ERP geometry and the audio-video loop.} (a) Three perspective windows of equal field of view on an ERP frame, on the sphere and as perspective views. Windows toward the poles stretch over a wide range of longitudes, and the left and right frame edges (cyan) are one meridian. (b) The latent at the first steps of a stage, schematically with 8 time cells; numbers give the original time cells, and the shift moves the loop boundary (red) into the interior of the clip. (c) First frame and $|\mathrm{last}-\mathrm{first}|\times4$ on \emph{plaza} for SpheRoPE~\cite{spherope2026}, which has no shift, and for \ours, whose video also moves less (\cref{tab:video}).}
  \label{fig:erploop}
\end{figure*}

\paragraph{Spherical generation.}
An ERP pixel at longitude $\lambda\in[-\pi,\pi)$ and latitude $\phi\in[-\pi/2,\pi/2]$ corresponds to the direction $(\cos\phi\sin\lambda,\ \sin\phi,\ \cos\phi\cos\lambda)$ on the unit sphere.
Following SpheRoPE~\cite{spherope2026}, the base stage replaces the horizontal rotary embedding with a spherical one, in which high-frequency components are quantized to integer harmonics so that they wrap exactly once around the longitude, and low-frequency components use the Cartesian coordinates on the sphere so that tokens at a pole share one embedding.
It also adds a guidance term that pulls the video prediction toward one conditioned on the panoramic geometry of the scene.
The guided prediction can be formulated as:
\begin{equation}
  D = D_u + w\,(D_c - D_u) + \gamma\,(D_g - D_c),
  \label{eq:geocfg}
\end{equation}
where $D_u$, $D_c$ and $D_g$ indicate the unconditional, conditional and geometry-conditioned video predictions, $D_g$ uses the scene prompt extended by a sentence that describes its panoramic geometry, $w$ indicates the classifier-free guidance scale, and $\gamma$ indicates the scale of the geometry guidance.

\paragraph{Cyclic latent shift.}
Following Mobius~\cite{bi2025mobius}, every denoising step $s$ rolls the latent $z_s$ along time by an offset that changes from step to step, calls the model on the rolled latent, and rolls its prediction back by the same offset, so that the loop boundary is denoised as an interior transition (\cref{fig:erploop}b).
The loop period $T$ is the length of the clip that the generator denoises in one pass, and the video latent has $N_v$ time cells over it.
This shifted denoising can be formulated as:
\begin{equation}
  \begin{aligned}
    \hat{v}_s &= \mathcal{S}_{-k_v(s)}\,\mathcal{F}\!\left(\mathcal{S}_{k_v(s)}\, z_s,\ \sigma_s\right),\\
    k_v(s) &= (k_0 + s\Delta) \bmod N_v,
  \end{aligned}
  \label{eq:shift}
\end{equation}
where $\mathcal{S}_k$ indicates rolling a latent by $k$ cells along time, $(\mathcal{S}_k z)_t = z_{(t+k)\bmod N_v}$, $\mathcal{F}$ indicates the guided model call at noise level $\sigma_s$, $\hat{v}_s$ indicates the prediction used to update $z_s$, and $k_0$ indicates the initial offset.
The stride $\Delta$ is coprime to $N_v$, so that $N_v$ consecutive steps place the loop boundary at all $N_v$ positions.
Because the shift is undone after every call, it does not accumulate, and between steps the latent stays in its original time order, which we call \emph{canonical time}.

\subsection{360\textdegree{} Audio-Video Loop}
\label{sec:video}

\paragraph{Principles.}
We turn the pretrained model into a generator of looping 360\textdegree{} video with audio (\cref{fig:erploop}) under two principles.
(i) \emph{Every module is periodic}: the shift makes only the denoiser periodic, so every module whose receptive field crosses the loop boundary or the ERP seam must treat time and longitude as cyclic, or it reintroduces the seam.
(ii) \emph{One clock for both modalities}: video and audio are shifted by the same physical time, so that they loop with one period and stay aligned.

\paragraph{Periodic two-stage pipeline.}
Following principle (i), and unlike Mobius, which has a single stage and no audio, we apply the shift of \cref{eq:shift} in both stages.
Both decoders decode the clip with its opposite end wrapped around as context, and the latent upsampler uses circular padding in time and longitude.
Each GroupNorm layer of the upsampler, however, normalizes a group with the mean and variance over the whole tensor, so changing the padding at the boundary shifts these statistics and thereby every output value, not only those near the boundary.
We therefore fix the statistics with a \emph{reference GroupNorm}.
We first run the upsampler once on the same latent with its original zero padding, a \emph{reference pass}, and record the input, output and per-group variance of every GroupNorm layer.
In the periodic pass, each layer then returns its reference output plus the change of its input, normalized by the reference variance, which can be formulated as:
\begin{equation}
  \mathrm{GN}_{\mathrm{ref}}(x) = y_{\mathrm{ref}} + g\odot\frac{x-x_{\mathrm{ref}}}{\sqrt{\nu_{\mathrm{ref}}+\epsilon}},
  \label{eq:refgn}
\end{equation}
where $x$ indicates the input of the layer in the periodic pass, $x_{\mathrm{ref}}$, $y_{\mathrm{ref}}$ and $\nu_{\mathrm{ref}}$ indicate its input, output and per-group variance recorded in the reference pass, $g$ indicates the learned scale of the layer, and $\epsilon$ indicates the small constant of GroupNorm.
For the input of the reference pass, \cref{eq:refgn} reproduces its output exactly; it adds no parameters and costs one extra pass of the upsampler.

\paragraph{Synchronized audio loop.}
The audio latent covers the same period with $N_a$ time cells of 40\,ms each, a different rate from the video.
Rolling both latents by the same number of cells would move them by different times and break synchronization.
Following principle (ii), we instead shift both by a common physical time: the audio is rolled by the number of cells closest to the video shift, and the rounding residual is added to the temporal position coordinate of the audio tokens, so that the two modalities share one time origin.
The audio shift $k_a$ and the residual $\delta$ can be formulated as:
\begin{equation}
  k_a = \mathrm{round}\!\left(k_v N_a / N_v\right),
  \qquad
  \delta = T\left(k_a/N_a - k_v/N_v\right),
  \label{eq:avshift}
\end{equation}
where $k_v$ indicates the video offset of \cref{eq:shift}.
The joint model call of \cref{eq:shift} can then be formulated as:
\begin{equation}
  \big(\hat{v}^{\mathrm{vid}}_s,\ \hat{v}^{\mathrm{aud}}_s\big) = \big(\mathcal{S}_{-k_v},\ \mathcal{S}_{-k_a}\big)\,\mathcal{F}\!\left(\mathcal{S}_{k_v} z^{\mathrm{vid}}_s,\ \mathcal{S}_{k_a} z^{\mathrm{aud}}_s,\ \sigma_s;\ \delta\right),
  \label{eq:avjoint}
\end{equation}
where $\mathcal{S}$ acts modulo $N_v$ on the video latent $z^{\mathrm{vid}}$ and modulo $N_a$ on the audio latent $z^{\mathrm{aud}}$, and $\delta$ enters only through the audio positions.
The residual is nonzero whenever $k_v N_a / N_v$ is not an integer, and it never exceeds half an audio cell (20\,ms).
The audio loops without any crossfade or normalization at the boundary.

\subsection{Localizing Sounding Objects on the Sphere}
\label{sec:localize}

\begin{figure}[t]
  \centering
  \definecolor{objA}{RGB}{230,30,180}\definecolor{objB}{RGB}{0,160,210}
  \includegraphics[width=\linewidth]{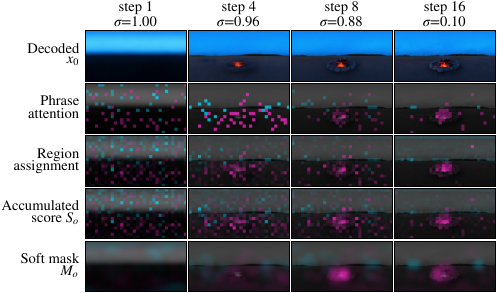}
  \caption{\textbf{Computing the sounding-object masks} (\cref{sec:localize}) on \emph{campfire} (\textcolor{objA}{campfire}, \textcolor{objB}{tree line}) over the denoising steps of the base stage, for one latent time cell averaged over blocks; each square is one video token. The campfire evidence concentrates on the object over the steps, while the tree line stays diffuse.}
  \label{fig:masks}
\end{figure}

We obtain one soft mask per sounding object from the attention of the generator, in a readout pass of the base stage that precedes the generation with audio branches (\cref{fig:pipeline}).
The pass reads how strongly each video token attends to the phrase of each object, assigns whole regions of tokens to objects, and accumulates these assignments over the denoising steps into masks (\cref{fig:masks}).
All maps live on the base-stage latent grid and are kept in canonical time.
Because a cell at latitude $\phi$ covers a solid angle proportional to $\cos\phi$, maps are averaged and smoothed with area weights, and neighborhoods wrap in longitude and cross the poles.

\paragraph{Phrase-attention readout.}
The scene prompt names each sounding object $o$ with a phrase whose text tokens are $P_o$ (\eg, ``washing machine'').
At every denoising step of the readout pass, we read the text cross-attention of the conditional pass in 12 of the 48 blocks (every fourth) and record the mass that each video token $i$ assigns to each phrase in every head $h$.
This mass can be formulated as:
\begin{equation}
  m^h_o(i) = \sum_{j\in P_o} \mathrm{softmax}_j\!\left(\frac{q^h_i\cdot k^h_j}{\sqrt{d}}\right),
  \label{eq:wordmass}
\end{equation}
where $q^h_i$ and $k^h_j$ indicate the query of video token $i$ and the key of text token $j$ in head $h$, and $d$ indicates the head dimension.
We compute it with indicator values so that the full video-by-text attention matrix is never materialized.

\paragraph{Region assignment.}
The mass of a single cell is noisy, so we assign whole regions rather than cells.
Tokens that render one object attend alike, so within each latent frame we link nearby cells whose self-attention distributions and value features are similar, and take the connected components as the regions $R$.
A phrase can also draw attention from the whole sphere, so we measure how much a region stands out: for each region and head, the enrichment $E^h_o(R)$ is the area-weighted mean of $m^h_o$ inside $R$ divided by its mean over the sphere.
Let $o^*$ be the object with the largest head-averaged enrichment and $\mu^h(R)=(E^h_{o^*}-E^h_{o'})/(E^h_{o^*}+E^h_{o'})$ its margin over the best other object $o'$.
The region is assigned to $o^*$ with a score that can be formulated as:
\begin{equation}
  c(R) = a\,\bar{\mu}\,\frac{\bar{E}-1}{\bar{E}+1},
  \label{eq:regionscore}
\end{equation}
where $\bar{E}$ and $\bar{\mu}$ indicate head averages and $a$ indicates the fraction of heads in which $o^*$ wins clearly.
The score is high only when the region is enriched, the winner is clear and the heads agree.
Regions below fixed thresholds on $a$, $\bar{\mu}$ or $\bar{E}$ stay unassigned, so cells that no phrase claims remain background.

\paragraph{Accumulation and soft masks.}
The evidence of a single step is scattered, especially early in the denoising (\cref{fig:masks}), so we accumulate it over the steps.
Region scores are written into their cells, moved back to canonical time by undoing the shift of \cref{eq:shift}, and accumulated with an exponential moving average into a score $S_o(x)$ per object and cell.
A cell $y$ becomes a \emph{seed} of $o$ when its score is high enough and $o$ clearly leads the next object.
Each seed spreads over the sphere by angle, and the soft mask can be formulated as:
\begin{equation}
  \begin{aligned}
    M_o(x) &= \max_{y}\, \beta(y)\,\kappa(\angle xy),\\
    \kappa(\theta) &= \frac{\exp\!\left(-\theta^2/(2\sigma_\kappa^2)\right)-\exp(-4.5)}{1-\exp(-4.5)},
  \end{aligned}
  \label{eq:softmask}
\end{equation}
where $y$ runs over the seeds of $o$ in the latent frame of $x$, $\angle xy$ indicates the angle between cells $x$ and $y$, and $\kappa$ indicates an angular falloff with $\sigma_\kappa=10$\textdegree{} that is 1 on the seed, about 0.6 at 10\textdegree{} and 0 beyond $3\sigma_\kappa$.
The gain $\beta(y)\in[0,1]$ is lower for isolated seeds than for dense clusters and for seeds that appeared in a single step, and the maximum keeps overlapping seeds from adding up.

The result is a soft mask $M_{o,l,t}$ per object for each of the blocks $l\in\{24,28,32\}$ and each latent time cell $t$, in canonical time; the audio branches use the maximum over the three blocks, which we write $M_o$.
No external detector or segmenter is used; \cref{fig:masks} shows how a mask forms over the steps.

\subsection{Object-level Ambisonics}
\label{sec:branches}
\label{sec:foa}

\begin{figure}[t]
  \centering
  \includegraphics[width=\linewidth]{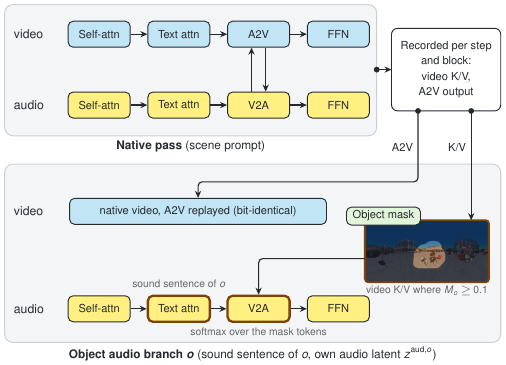}
  \caption{\textbf{An object branch in one transformer block.} The branch runs only the audio stream, with its own sound sentence and V2A restricted to the object's mask; it reuses the video keys, values and A2V output recorded in the native pass, so the video is unchanged.}
  \label{fig:branches}
\end{figure}

\paragraph{In-generation audio branches.}
For each object $o$ (\cref{fig:branches}), an audio branch runs the same denoiser on its own audio latent $z^{\mathrm{aud},o}$ alongside the native pass, in both stages, with two changes: the audio text is a sound sentence of $o$, and V2A attends only to the video tokens in its mask ($M_o\ge0.1$), with the softmax renormalized over them and a bounded bias toward tokens with a higher mask value.
The sentence sets \emph{what} the branch sounds like, V2A sets \emph{when}, and the mask sets \emph{which} object it follows (\cref{tab:v2a}).
Each branch replays the A2V outputs recorded in the native pass, the only path from audio to video, so the video stays bit-identical; it also shares the initial noise, schedule and shift of the native audio (\cref{eq:avshift}), so each track loops with the video.
A background bed is generated in the same way from the tokens that no mask claims.

\paragraph{Placement from the masks.}
In FOA (ACN order, SN3D normalization), a mono signal $s(t)$ from the unit direction $\mathbf{u}=(u_x,u_y,u_z)$ (front, left, up) is encoded as $(W,Y,Z,X)=s(t)\,(1,\,u_y,\,u_z,\,u_x)$.
The location of an object is the peak of its mask averaged over blocks and time, the same readout that \cref{tab:loc} evaluates.
We restrict its mask to the cap within 22.5\textdegree{} of this peak, two latent cells, which removes the low attention spread over the rest of the sphere.
For every video latent time cell $t$ and every recorded block $l$, we then compute the area-weighted first moment of the restricted mask on the sphere, which can be formulated as:
\begin{equation}
  \mathbf{m}_{l,t} = \frac{\sum_{i} \omega_i\,\tilde M_{l,t,i}\,\mathbf{u}_i}{\sum_i \omega_i\,\tilde M_{l,t,i}},
  \label{eq:moment}
\end{equation}
where $i$ runs over ERP cells with direction $\mathbf{u}_i$ and solid angle $\omega_i$, and $\tilde M_{l,t,i}$ indicates the value at cell $i$ of the restricted mask $M_{o,l,t}$, scaled to a unit maximum.
The block moments are averaged over the blocks in which the mask is non-empty, $\mathbf{m}_t=(1/|L_t|)\sum_{l\in L_t}\mathbf{m}_{l,t}$, so that disagreement between blocks lowers the directivity instead of being resolved by a maximum.
Since $\|\mathbf{m}_t\|\le1$, the moment directly serves as the directional gain: the mono track is encoded with $(1,m_{t,y},m_{t,z},m_{t,x})$, and the bed omnidirectionally.
The FOA mix is the sum of all object tracks and loops with the video.

%% file: sec/4-experiments.tex
\section{Experiments}
\label{sec:exp}

We use 20 text prompts of static 360\textdegree{} scenes (the \emph{test scenes}), each naming two sounding objects (40 in total) with one sound sentence per object.
For ambisonics we use 20 \emph{impact scenes}: of the 64 scenes we generated with FOA, the 20 whose video shows visible impacts, selected without listening to any audio.
Since generated scenes have no reference, each sounding object is marked by a human-verified box, against which all localization and direction metrics are computed.
The audio cascade follows~\cite{omnidream2026}: Grounded-SAM2~\cite{ren2024groundedsam,ravi2024sam2} on perspective tiles selects each object, MMAudio~\cite{cheng2025mmaudio} generates its sound from a 90\textdegree{} crop with our sound sentence, and the moment of its mask (\cref{eq:moment}) places it.
Metric definitions, the audio comparison on the test scenes and further ablations are in \suppstats.

\subsection{Quantitative Results}
\label{sec:exp_quant}

\begin{table*}[t]
  \centering
  \footnotesize
  \setlength{\tabcolsep}{4.5pt}
  \begin{tabular}{@{}lccccccc@{}}
    \toprule
    & \multicolumn{3}{c}{Direction (rad), protocol of~\cite{liu2025omniaudio}} & \multicolumn{2}{c}{Object level} & \multicolumn{2}{c}{Synchronization} \\
    \cmidrule(lr){2-4}\cmidrule(lr){5-6}\cmidrule(l){7-8}
    Method & $\Delta_{\mathrm{abs}}\theta\downarrow$ & $\Delta_{\mathrm{abs}}\phi\downarrow$ & $\Delta\mathrm{Angular}\downarrow$
      & Det.$\uparrow$ & DoA (\textdegree)$\downarrow$ & DeSync (s)$\downarrow$ & $\Delta_{+2\,\mathrm{s}}\uparrow$ \\
    \midrule
    Random direction & 1.26 & 0.58 & 1.27 & 0.58 & 71.1 & -- & -- \\
    OmniAudio~\cite{liu2025omniaudio} & 0.77 & 0.52 & 0.88 & 0.53 & 64.2 & 1.215 & $-$0.005 \\
    MMAudio~\cite{cheng2025mmaudio} + Grounded-SAM2~\cite{ren2024groundedsam} & 0.50 & \textbf{0.24} & 0.60 & 0.55 & 51.4 & 0.995 & $+$0.150 \\
    \textbf{\ours} & \textbf{0.49} & 0.29 & \textbf{0.49} & \textbf{0.75} & \textbf{38.0} & \textbf{0.785} & $+$\textbf{0.755} \\
    \bottomrule
  \end{tabular}
  \caption{\textbf{Ambisonics (FOA) on the 20 impact scenes (40 sounding objects),} selected for visible impacts in the video.
  Direction follows~\cite{liu2025omniaudio,heydari2025immersediffusion} against annotated boxes and scores the dominant source only, so its values are not comparable to those reported in~\cite{liu2025omniaudio}.
  $\Delta_{+2\,\mathrm{s}}$ is the increase of DeSync~\cite{iashin2024synchformer} when the video is advanced by 2\,s.}
  \label{tab:audio}
\end{table*}

\paragraph{Ambisonics.}
\label{sec:exp_audio}
As shown in \cref{tab:audio}, \ours has the lowest mean azimuth and angular error and a much lower object-level error than OmniAudio (DoA 38.0\textdegree{} vs.\ 64.2\textdegree), although OmniAudio receives our generated 360\textdegree{} video as input.
Against the cascade, the margin is smaller (DoA 38.0\textdegree{} vs.\ 51.4\textdegree), and \ours detects more of the sounding objects (0.75 vs.\ 0.55).
Advancing the video by 2\,s raises the DeSync of \ours by 0.755\,s, against 0.150\,s for the cascade and $-$0.005\,s for OmniAudio, so the FOA follows the timing of the video; its DeSync is also the lowest of the three (0.785 vs.\ 0.995 and 1.215\,s).
Splitting the native audio into object tracks keeps its DeSync (0.785 vs.\ 0.775\,s) and raises its response to the advance (0.755 vs.\ 0.555\,s).
On the test scenes, which also contain ambient sources, the response is smaller (0.470\,s).

\begin{figure}[t]
  \centering
  \includegraphics[width=\linewidth]{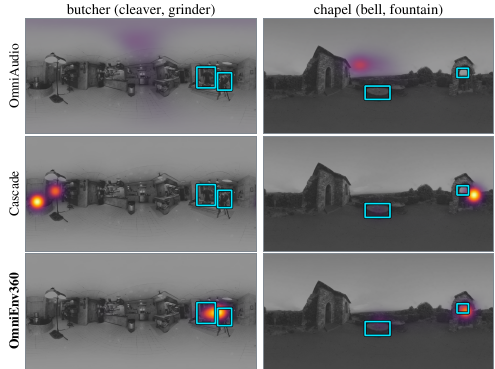}
  \caption{\textbf{Directional energy of the FOA} on the two impact scenes where \ours gains most over the cascade in DoA; cyan boxes mark the sounding objects. Over all impact scenes the gap is smaller (\cref{tab:audio}).}
  \label{fig:energy}
\end{figure}

\begin{table*}[t]
  \centering
  \footnotesize
  \setlength{\tabcolsep}{4.0pt}
  \begin{tabular}{@{}lccccccccccc@{}}
    \toprule
    & & \multicolumn{4}{c}{Loop boundary} & Seam & \multicolumn{5}{c}{VBench~\cite{huang2024vbench}} \\
    \cmidrule(lr){3-6}\cmidrule(lr){7-7}\cmidrule(l){8-12}
    Method & Motion & MSE$\downarrow$ & Loop-C$\uparrow$ & RMS$\downarrow$ & Flow ratio$\to$1 & ratio$\to$1 & Subj.$\uparrow$ & Backg.$\uparrow$ & Smooth.$\uparrow$ & Aesth.$\uparrow$ & Imag.$\uparrow$ \\
    \midrule
    PanoWan~\cite{xia2025panowan} (trained, Wan2.1) & 1.19 & 184.8 & 0.969 & 12.75 & 6.27 & 2.19 & 0.987 & 0.987 & 0.995 & \textbf{0.571} & \textbf{69.1} \\
    DynamicScaler~\cite{liu2025dynamicscaler}$^\ast$ & 4.16 & 51.6 & 0.969 & 6.72 & 1.64 & 2.76 & 0.974 & 0.966 & 0.994 & 0.547 & 64.3 \\
    SpheRoPE~\cite{spherope2026} & 0.88 & 220.8 & 0.957 & 13.56 & 5.96 & \textbf{1.46} & 0.972 & 0.977 & 0.997 & 0.549 & 65.3 \\
    SpheRoPE + Mobius~\cite{bi2025mobius} shift & 0.79 & 48.3 & 0.984 & 6.48 & 3.81 & 1.62 & 0.990 & 0.984 & 0.997 & 0.548 & 63.2 \\
    \textbf{\ours} & 0.39 & \textbf{2.90} & \textbf{0.994} & \textbf{1.75} & \textbf{1.63} & 1.77 & \textbf{0.995} & \textbf{0.992} & \textbf{0.998} & 0.537 & 60.5 \\
    \bottomrule
  \end{tabular}
  \caption{\textbf{Looping 360\textdegree{} video on the 20 test scenes.}
  All methods except PanoWan (official code, $896{\times}448$, 81 frames at 15\,fps) use LTX-2.3 with the same LoRA, prompt, seed and steps; $^\ast$re-implemented on LTX-2.3.
  The loop boundary follows~\cite{bi2025mobius} and Loop-C~\cite{wang2024loopanimate}, and a ratio of 1 means no difference from an ordinary frame pair or column pair.}
  \label{tab:video}
\end{table*}

\paragraph{Looping 360\textdegree{} video.}
\label{sec:exp_video}
\Cref{tab:video} compares the video of \ours with 360\textdegree{} generators; SpheRoPE and SpheRoPE with a Mobius-style latent shift use the same backbone and spherical embedding as \ours, so they isolate the loop.
\ours has a much smaller loop boundary than all other methods (first/last MSE 2.9 against 48--221, Loop-C 0.994 against 0.957--0.984), and neither SpheRoPE nor PanoWan loops.
Shifting the video latent closes much of the boundary of SpheRoPE, and the rest is closed by full-period cyclic decoding and reference GroupNorm (\cref{sec:exp_ablation}).
\ours also moves less (0.39 vs.\ 0.88\,px/s for SpheRoPE), and a still video loops more easily (\cref{sec:limits}).
After compensating motion with optical flow, its boundary is still close to an ordinary frame pair (ratio 1.63), while the ratios of SpheRoPE, SpheRoPE with shift and PanoWan are 2.3--3.8 times larger; DynamicScaler matches it (1.64) only through four times more frame-to-frame change.
At the longitude seam \ours (1.77) is closer to an ordinary column pair than DynamicScaler (2.76) and PanoWan (2.19) and slightly worse than SpheRoPE (1.46); on VBench it has the highest subject and background consistency and motion smoothness, but lower imaging quality than SpheRoPE (60.5 vs.\ 65.3) and PanoWan (69.1).

\subsection{Qualitative Results}
\label{sec:exp_qual}

\paragraph{Directional energy.}
\Cref{fig:energy} shows the two scenes where \ours gains most over the cascade: the energy of \ours lies on a sounding object, that of the cascade beside one, and that of OmniAudio is diffuse.
\providecommand{\suppdemo}{}\suppdemo  %

\subsection{Ablation Studies}
\label{sec:exp_ablation}

\Cref{tab:loc,tab:v2a} isolate the mask source and what V2A reads.

\begin{table}[t]
  \centering
  \footnotesize
  \setlength{\tabcolsep}{3.0pt}
  \resizebox{\linewidth}{!}{%
  \begin{tabular}{@{}lccccc@{}}
    \toprule
    Mask source & Miss$\downarrow$ & Hit$\uparrow$ & Mean\textdegree$\downarrow$ & Med.\textdegree$\downarrow$ & IoU$\uparrow$ \\
    \midrule
    Grounded-SAM2, ERP & 9 & 0.38 & 55.9 & 71.9 & 0.126 \\
    Grounded-SAM2, tiles & 2 & 0.43 & 52.8 & 34.7 & 0.135 \\
    OOOPS~\cite{zheng2024ops}, ERP & 8 & 0.32 & 59.5 & 66.5 & 0.160 \\
    V2A attention & \textbf{0} & 0.30 & 64.9 & 59.0 & 0.106 \\
    \textbf{Video$\to$text attention (\ours)} & \textbf{0} & \textbf{0.57} & \textbf{30.4} & \textbf{15.4} & \textbf{0.162} \\
    \bottomrule
  \end{tabular}}
  \caption{\textbf{Mask source:} localization of the 40 sounding objects against annotated boxes, with a miss counted as 90\textdegree. Segmenters keep their top-scoring instance.}
  \label{tab:loc}
\end{table}

\begin{table}[t]
  \centering
  \footnotesize
  \setlength{\tabcolsep}{3.2pt}
  \resizebox{\linewidth}{!}{%
  \begin{tabular}{@{}lccccc@{}}
    \toprule
    V2A of each branch reads & DeSync$\downarrow$ & $\Delta_{+2\,\mathrm{s}}\uparrow$ & IB$\uparrow$ & Margin$\uparrow$ & $r$ \\
    \midrule
    \textbf{Its own mask (\ours)} & 0.825 & $+$0.470 & 0.147 & 0.145 & 0.431 \\
    All video tokens & \textbf{0.800} & \textbf{$+$0.600} & \textbf{0.152} & 0.136 & 0.538 \\
    The other object's mask & 0.815 & $+$0.535 & 0.136 & 0.087 & 0.513 \\
    No video token (off) & 1.010 & $+$0.225 & 0.123 & \textbf{0.156} & 0.299 \\
    \bottomrule
  \end{tabular}}
  \caption{\textbf{What the V2A of an object branch reads} (20 scenes, 40 objects). IB: ImageBind~\cite{girdhar2023imagebind} similarity; \emph{Margin}: CLAP~\cite{wu2023clap} margin to the other sentences of the scene; $r$: correlation of the two tracks of a scene.}
  \label{tab:v2a}
\end{table}

\paragraph{Mask source.}
\label{sec:exp_loc}
Against segmenters given the same object phrase (\cref{tab:loc}), our masks have a lower mean error than those that pick a single instance (30.4\textdegree{} vs.\ 52.8\textdegree{} for Grounded-SAM2 on perspective tiles), and on ERP both segmenters return no mask for 8--9 of the 40 objects.
An oracle choice of instance brings tiled Grounded-SAM2 to 23.3\textdegree{}: its top-scoring instance is often not the one that sounds.
Our masks come from the generator's own reading of the prompt and mark the tokens rendered for the phrase, whereas a segmenter has to choose among the matching instances from the finished pixels.
Among the attention maps of the generator, only video-to-text attention localizes the sounding objects: cross-modal attention stays far from them (65--70\textdegree; \suppstats), since the audio stream is a single track whose tokens carry no object identity.
\textbf{Grounded-SAM2 masks} inside the same branches keep the synchronization (DeSync 0.770 vs.\ 0.825\,s), so the timing comes from the branches rather than from the mask source, but they place the objects less accurately (DoA 48.4\textdegree{} vs.\ 40.4\textdegree{} on the test scenes).

\paragraph{What V2A reads.}
\textbf{Without V2A} (\cref{tab:v2a}), the tracks lose the timing of the video on the 9 test scenes with visible impacts (response to a 2\,s advance 0.944 to $-$0.122\,s; DeSync 0.533 to 1.122\,s); over all 20 test scenes the change is smaller (response 0.470 to 0.225\,s; DeSync 0.825 to 1.010\,s).
\textbf{All video tokens} match \ours on synchronization but make the two tracks of a scene more alike ($r$ 0.43 vs.\ 0.54), and \textbf{the other object's mask} moves a track away from its own sound sentence (margin 0.145 vs.\ 0.087).
Only the own mask keeps timing, identity and separation together.

\paragraph{What closes the loop.}
Starting from SpheRoPE with a Mobius-style shift, we add the parts of \ours one at a time (first/last MSE over the 20 scenes).
\textbf{Full-period cyclic decoding} closes most of the boundary (48.3 to 4.84), \textbf{the joint audio-video shift} and \textbf{periodic upsampler padding} do not lower it further (6.73 and 7.58), and \textbf{reference GroupNorm} in the upsampler lowers it to 2.90.
The joint shift is what makes the audio loop with the video, which these video metrics do not measure.

%% file: sec/5-conclusion.tex
\section{Conclusion}
\label{sec:conclusion}

We presented \ours, a training-free method that generates a looping 360\textdegree{} video and object-level FOA from text with a single pretrained audio-video model.
The generator already knows where each sounding object is: its video-to-text attention, read and aggregated on the sphere, locates sounding objects with a lower median error than a tiled segmenter.
Object audio branches inside the same denoising process give each object its own sound with the video unchanged; V2A ties each track to the timing of visible impacts in the video and the mask decides whose sound it carries.
As a result, on scenes with visible impacts the FOA follows the video more closely than the audio of a segmenter-based cascade, and video and audio loop with one period.

\paragraph{Limitations.}
\label{sec:limits}
The direction error is still large (38.0\textdegree{} at the object level on the impact scenes), and timing is followed mainly where there are visible events.
The loop constraint comes with less motion than SpheRoPE (0.39 vs.\ 0.88\,px/s) and a lower VBench imaging score (60.5 vs.\ 65.3).
All results use a static camera and a 5\,s period at $2048{\times}1024$, FOA limits the spatial resolution, and each object adds one denoiser call per step.

%% file: sec/X-suppl.tex
\section{Two-stage Cascade Details}
\label{sec:supp_cascade}

\paragraph{Stages and grids.}
All results use LTX-2.3~\cite{hacohen2026ltx2} with its distilled LoRA and one seed, and give a $2048{\times}1024$ ERP video of 128 frames (25.6\,fps) with 5\,s of FOA.
The base stage denoises a $16{\times}16{\times}32$ video latent (time $\times$ latitude $\times$ longitude) for 16 steps with the guidance of \cref{eq:geocfg} ($w=3$, $\gamma=3$) and the native multimodal audio guidance of LTX-2.3 (CFG 7).
The latent upsampler doubles the spatial resolution to $16{\times}32{\times}64$, and the refinement stage denoises it for 16 steps from $\sigma_0=0.75$ to $0$ with the distilled LoRA and no guidance.
The latent shift (stride $\Delta=3$, so that the 16 steps of a stage place the loop boundary at every position once), the audio shift of \cref{eq:avshift} and circular padding are applied in both stages.
The audio decoder is causal and needs a long left context, so we decode with 64 cells of circular context before and 16 after and keep exactly $T$ seconds of samples (240{,}000 at 48\,kHz for $T=5$\,s).
The upsampler keeps zero padding in latitude. Changing its padding would change the statistics that each GroupNorm layer computes over the whole tensor, so we first run the native upsampler and record, for every normalization layer, its input, output and per-group variance, and in the periodic run each layer is replaced by the reference GroupNorm of \cref{eq:refgn}.

\begin{table}[t]
  \centering
  \footnotesize
  \setlength{\tabcolsep}{1.5pt}
  \begin{tabular}{@{}lcccc@{}}
    \toprule
    Cumulative configuration & Frames & MSE$\downarrow$ & Loop-C$\uparrow$ & RMS$\downarrow$ \\
    \midrule
    SpheRoPE + Mobius shift & 121 & 48.33 & 0.984 & 6.49 \\
    + Full-period cyclic decoding & 128 & 4.84 & 0.992 & 2.21 \\
    + Joint audio-video shift & 128 & 6.73 & 0.993 & 2.47 \\
    + Periodic upsampler padding & 128 & 7.58 & 0.995 & 2.51 \\
    + Reference GroupNorm (\ours) & 128 & 2.90 & 0.994 & 1.75 \\
    \bottomrule
  \end{tabular}
  \caption{\textbf{Cumulative video-loop ablation} on the 20 test scenes; mean of the loop-boundary metrics of \cref{tab:video}. The first row has a different frame count, so the first step also changes the clip length and frame rate. The joint shift makes the audio loop with the video, which these video metrics do not measure.}
  \label{tab:loop_abl}
\end{table}

\paragraph{Object masks.}
The masks $M_{o,l,t}$ have shape $3\times O\times16\times16\times32$: blocks 24, 28 and 32, $O$ objects and the base-stage latent grid, in canonical (unshifted) time.
In the refinement stage they are resized to the $16{\times}32{\times}64$ grid.

\paragraph{Localization thresholds.}
\emph{Regions.} Two cells of a latent frame closer than 18\textdegree{} are linked when their self-attention distributions over 32 sampled anchor keys have a Bhattacharyya affinity of at least 0.9 and their value features a cosine of at least 0.75.
\emph{Assignment.} In \cref{eq:regionscore}, $a$ counts the heads in which $o^*$ wins with $E^h\ge1.5$ and $\mu^h\ge0.15$, and regions with $a<0.5$, $\bar{\mu}<0.15$ or $\bar{E}<1.5$ stay unassigned.
\emph{Accumulation.} The exponential moving average over steps has a decay of 0.8; a cell $y$ becomes a seed of $o$ when $S_o(y)\ge0.015$ and $o$ leads the next object by a relative margin of 0.15.
\emph{Soft masks.} The gain $\beta(y)$ of \cref{eq:softmask} grows with the number of steps in which $y$ was a seed and is full after two, and $M_o$ is computed on a 4$\times$ finer grid and area-pooled to the latent grid.

\paragraph{Unchanged video.}
At every step the native denoiser runs first and its A2V outputs are recorded; each branch replays them, so its video prediction is bit-identical to the native one, which we check at every step of both stages. The mask of each branch is rolled with the shift of \cref{eq:avshift}.

\paragraph{Renoising the branches at the refinement stage.}
At the entry of the refinement stage each branch is renoised with the same noise as the native audio,
\begin{equation}
  z^{\mathrm{aud},o} = z^{\mathrm{aud}} + (1-\sigma_0)\,(\hat z^{\mathrm{aud},o} - \hat z^{\mathrm{aud}}),
  \label{eq:branchrenoise}
\end{equation}
where $z^{\mathrm{aud}}$ is the renoised native audio and $\hat z^{\mathrm{aud},o}$, $\hat z^{\mathrm{aud}}$ are the base-stage results of the branch and the native audio.
The branch is then refined with the native refinement denoiser and distilled LoRA, with replayed A2V and V2A restricted to its mask.

\paragraph{Background bed.}
The bed reads only the video tokens that no object claims: a token is excluded if, for any object, the maximum of its mask over the three blocks is at least 0.1, the same boundary the object branches use.
Object branches and the bed therefore never share a video key.

\paragraph{FOA encoding.}
The mono track of a branch is the mean of its generated stereo channels.
Inside the 22.5\textdegree{} cap, the length of the first moment stays close to one (mean 0.88), which gives a nearly point-like source.
The encoding coefficients are interpolated linearly between latent time cells, across the loop boundary, and cells without a mask fall back to W only.

\section{Limitations in Detail}
\emph{Audio.}
On the test scenes a dedicated video-to-audio cascade matches its sound sentences more often (38/40 vs.\ 28/40); one sentence per object can weaken the events of sparse sources, and the object tracks of a scene remain partly correlated ($r=0.43$), in part because every branch starts from the noise of the native audio.
The direction error is still large (38.0\textdegree{} at the object level on the impact scenes, 40.4\textdegree{} on the test scenes): some peaks fall on the wrong place, and objects can mask each other in the mix, which costs detections (0.75 and 0.78).
Most missed objects are 5--20\,dB quieter than the other object of their scene; scaling both objects to equal band energy detects more of them (Det.\ 0.80 vs.\ 0.75 on the impact scenes) and lowers DoA (32.1\textdegree{} vs.\ 38.0\textdegree), but worsens the dominant direction ($\Delta$Angular 0.66 vs.\ 0.49) and mostly raises steady sources over impacts, so we keep the generated levels.
Timing is followed mainly where there are visible events; on ambient scenes the audio barely responds to a shift of the video.
FOA limits the spatial resolution, and we model neither distance nor reverberation.
\emph{Video.}
The loop constraint comes with less motion than SpheRoPE (0.39 vs.\ 0.88\,px/s) and a lower VBench imaging score (60.5 vs.\ 65.3); the camera is static, and some pole distortion remains because the VAE has no spherical padding.
All results use a 5\,s period at $2048{\times}1024$: running the base stage at a higher resolution raises the horizon (by about 11\textdegree{} at $1920{\times}960$), and masks and branches are defined on the 5\,s grid; longer periods are left for future work.
\emph{Cost and evaluation.}
Each object adds one denoiser call per step, so the cost grows with the number of objects; a 5\,s scene takes under an hour on one 80\,GB GPU (peak 59\,GB).
Generated scenes have no reference FOA, so we score directions against annotated boxes on two sets of 20 scenes with two sounding objects each. The impact scenes were selected for visible impacts in the video, without listening to any audio, and we have not run a listening study.

\section{Detailed Experimental Analysis}
\label{sec:supp_stats}

\paragraph{Evaluation protocol.}
\emph{Metric definitions.} In \cref{tab:loc}, Miss counts the objects for which a method returns nothing in all 4 frames, Hit means that the predicted location (the peak of the map or the centroid of the mask) lies inside the object's box, Mean and Med.\ are the angle from that location to the box center, and IoU is area-weighted against the box.
In \cref{tab:audio}, intensity-map peaks are matched one-to-one to the sounding objects: Det.\ is the fraction of matched objects and DoA the mean angular error, with a miss counted as 90\textdegree. DeSync is measured on 90\textdegree{} views toward each object, and CLAP counts the objects whose track it assigns to its own sound sentence.
In \cref{tab:video}, Motion is the mean optical flow (px/s at $512{\times}256$). The loop boundary, between the last and the first frame, uses MSE, the CLIP similarity Loop-C, the RMS change in gray levels, and the flow-compensated residual of that frame pair over the median within the clip. Seam is the change across the longitude seam over the median change between neighboring columns. VBench does not penalize pole stretching or duplicated objects.
In \cref{tab:v2a}, Margin is the CLAP similarity of the final track to its own sound sentence minus the highest similarity to another sentence of the scene, and $r$ is the correlation of the envelopes of the two object tracks of a scene. In all variants of this table the video is identical.

\emph{Localization (\cref{tab:loc}).} Evaluated on 160 rows (40 objects at 4 frames each). For attention maps the predicted location is the peak of the map averaged over the clip or over the stated window; for segmenters it is the centroid of the mask in that frame. An empty result counts as 90\textdegree{} because a random peak lands about 90\textdegree{} away. IoU uses the map $\ge0.1$ or the mask. Cross-modal maps weight each audio token by its attention to the object's phrase in the audio text, minus the map of uniform weights. Segmenters receive the same object phrase as our readout.
\emph{Ambisonics (\cref{tab:audio}).} The direction metrics compare the direction of the clip's mean intensity vector with a reference direction. No reference FOA exists for generated scenes, so the reference is the box center of the sounding object nearest to the estimate. A larger $\Delta_{+2\,\mathrm{s}}$ means that the audio follows the timing of the video, and the semantics metric compares a track's own sound sentence with the other object's. Placement ablations share the CLAP of \ours because they re-encode the same tracks; the synchronization of the unit-gain and top-30\% rows is not re-measured. The cascade gives no direction on one impact scene, so its direction metrics use 19 scenes.
\emph{Video (\cref{tab:video}).} All methods except PanoWan run at $2048{\times}1024$ with 16 steps. DynamicScaler is re-implemented on LTX-2.3 with the longitude windows and time shifts of~\cite{liu2025dynamicscaler} and low- and high-resolution passes. SpheRoPE + Mobius shift rolls the video latent in time at every step of both stages, without the audio shift and the periodic upsampler and decoders of \ours. RMS is measured on gray levels 0--255, and a flow ratio of 1 means that the boundary looks like any other frame pair. VBench treats the ERP frame as a perspective video; its dynamic degree is near 0 for every method and is omitted.
\emph{V2A (\cref{tab:v2a}).} All variants use the same sound sentences and A2V replay, and only V2A changes, in both stages. IB is measured on the same object views as DeSync. A lower $r$ means better separated tracks.

\begin{table}[t]
  \centering
  \footnotesize
  \setlength{\tabcolsep}{3.0pt}
  \begin{tabular}{@{}lccccc@{}}
    \toprule
    Readout window of \ours & Miss$\downarrow$ & Hit$\uparrow$ & Mean\textdegree$\downarrow$ & Med.\textdegree$\downarrow$ & IoU$\uparrow$ \\
    \midrule
    Whole clip & 0 & 0.57 & 30.4 & 15.4 & 0.162 \\
    1\,s (3 latent frames) & 1 & 0.46 & 39.2 & 19.5 & 0.162 \\
    Single latent frame & 1 & 0.38 & 48.5 & 29.8 & 0.162 \\
    \bottomrule
  \end{tabular}
  \caption{\textbf{Shorter readout windows} for the localization of the 40 sounding objects, with the metrics of \cref{tab:loc}.}
  \label{tab:loc_window}
\end{table}

\begin{table}[t]
  \centering
  \footnotesize
  \setlength{\tabcolsep}{3.0pt}
  \resizebox{\linewidth}{!}{%
  \begin{tabular}{@{}lccccc@{}}
    \toprule
    Map & Miss$\downarrow$ & Hit$\uparrow$ & Mean\textdegree$\downarrow$ & Med.\textdegree$\downarrow$ & IoU$\uparrow$ \\
    \midrule
    \multicolumn{6}{@{}l}{\emph{Attention of the generator (base stage)}} \\
    \quad Video$\to$text (\ours) & \textbf{0} & 0.57 & 30.4 & 15.4 & 0.162 \\
    \quad V2A, blocks 24/28/32 & \textbf{0} & 0.28 & 67.6 & 69.3 & 0.088 \\
    \quad V2A, 12 blocks & \textbf{0} & 0.30 & 64.9 & 59.0 & 0.106 \\
    \quad A2V, blocks 24/28/32 & \textbf{0} & 0.20 & 69.7 & 67.3 & 0.027 \\
    \midrule
    \multicolumn{6}{@{}l}{\emph{Segmenters, top-scoring instance}} \\
    \quad Grounded-SAM2, ERP & 9 & 0.38 & 55.9 & 71.9 & 0.126 \\
    \quad Grounded-SAM2, tiles & 2 & 0.43 & 52.8 & 34.7 & 0.135 \\
    \quad OOOPS~\cite{zheng2024ops}, ERP & 8 & 0.32 & 59.5 & 66.5 & 0.160 \\
    \midrule
    \multicolumn{6}{@{}l}{\emph{Segmenters, best instance (oracle)}} \\
    \quad Grounded-SAM2, ERP & 9 & 0.49 & 42.6 & 16.4 & 0.172 \\
    \quad Grounded-SAM2, tiles & 2 & \textbf{0.70} & \textbf{23.3} & \textbf{9.6} & \textbf{0.231} \\
    \quad OOOPS, ERP & 8 & 0.49 & 41.0 & 20.3 & 0.221 \\
    \bottomrule
  \end{tabular}}
  \caption{\textbf{Full localization results} for the 40 sounding objects (extends \cref{tab:loc}). \emph{Oracle} picks, per frame, the instance with the largest IoU against the box.}
  \label{tab:loc_full}
\end{table}

\paragraph{Localization.}
\Cref{tab:loc_full} extends \cref{tab:loc} with the cross-modal attention maps of the generator and with oracle instance choices for the segmenters.
Video-to-text attention is the only attention of the generator that localizes them.
Maps read from the cross-modal attention stay far from the objects (mean error 65--70\textdegree): the audio stream is a single track, so its tokens carry no object identity, and weighting them by the audio text does not recover it.
Averaging the map over time before taking its peak lowers the mean error from 48.5\textdegree{} for a single latent frame to 30.4\textdegree{}: wrong peaks move between frames, while the object stays in place.
A window of about 1\,s, short enough to follow moving objects, already gives 39.2\textdegree{}; our test scenes are static, so we do not evaluate moving sources.

Against segmenters that receive the same object phrase, our masks have the lowest error of all methods that pick a single instance (mean 30.4\textdegree{} vs.\ 52.8\textdegree{} for Grounded-SAM2 with perspective tiles; median 15.4\textdegree{} vs.\ 34.7\textdegree; 55.9\textdegree{} on ERP and 59.5\textdegree{} for OOOPS).
On ERP, both segmenters return no mask for 8--9 of the 40 objects; tiling recovers all but 2.
When an oracle picks the instance that best overlaps the box, tiled Grounded-SAM2 is more accurate (23.3\textdegree): the segmenter outlines objects well, but its top-scoring instance is often not the one that sounds.
Our masks are more accurate than the ERP oracles (42.6\textdegree{} and 41.0\textdegree) without being told which instance to pick.

\begin{table*}[t]
  \centering
  \footnotesize
  \setlength{\tabcolsep}{4.5pt}
  \begin{tabular}{@{}lcccccccc@{}}
    \toprule
    & \multicolumn{3}{c}{Direction (rad), protocol of~\cite{liu2025omniaudio}} & \multicolumn{2}{c}{Object level} & \multicolumn{2}{c}{Synchronization} & Semantics \\
    \cmidrule(lr){2-4}\cmidrule(lr){5-6}\cmidrule(lr){7-8}\cmidrule(l){9-9}
    Method & $\Delta_{\mathrm{abs}}\theta\downarrow$ & $\Delta_{\mathrm{abs}}\phi\downarrow$ & $\Delta\mathrm{Angular}\downarrow$
      & Det.$\uparrow$ & DoA (\textdegree)$\downarrow$ & DeSync (s)$\downarrow$ & $\Delta_{+2\,\mathrm{s}}\uparrow$ & CLAP$\uparrow$ \\
    \midrule
    LTX-2.3 native audio, W only~\cite{hacohen2026ltx2} & -- & -- & -- & 0.00 & 90.0 & \textbf{0.705} & $+$\textbf{0.655} & -- \\
    Random direction & 1.01 & 0.56 & 1.18 & 0.47 & 70.4 & -- & -- & -- \\
    OmniAudio~\cite{liu2025omniaudio} & 0.80 & 0.51 & 0.98 & 0.53 & 68.6 & 1.020 & $+$0.205 & -- \\
    MMAudio~\cite{cheng2025mmaudio} + Grounded-SAM2~\cite{ren2024groundedsam} & 0.66 & \textbf{0.29} & 0.76 & 0.65 & 47.7 & 1.035 & $-$0.005 & \textbf{38/40} \\
    \textbf{\ours} & \textbf{0.57} & \textbf{0.28} & \textbf{0.63} & \textbf{0.78} & \textbf{40.4} & 0.825 & $+$0.470 & 28/40 \\
    \bottomrule
  \end{tabular}
  \caption{\textbf{Ambisonics (FOA) on the 20 test scenes (40 sounding objects)}, with the metrics of \cref{tab:audio}. These are the test scenes of \cref{tab:loc}, chosen without regard to impacts.}
  \label{tab:audio_general}
\end{table*}

\begin{table*}[t]
  \centering
  \footnotesize
  \setlength{\tabcolsep}{4.5pt}
  \begin{tabular}{@{}lcccccccc@{}}
    \toprule
    & \multicolumn{3}{c}{Direction (rad), protocol of~\cite{liu2025omniaudio}} & \multicolumn{2}{c}{Object level} & \multicolumn{2}{c}{Synchronization} & Semantics \\
    \cmidrule(lr){2-4}\cmidrule(lr){5-6}\cmidrule(lr){7-8}\cmidrule(l){9-9}
    Variant & $\Delta_{\mathrm{abs}}\theta\downarrow$ & $\Delta_{\mathrm{abs}}\phi\downarrow$ & $\Delta\mathrm{Angular}\downarrow$
      & Det.$\uparrow$ & DoA (\textdegree)$\downarrow$ & DeSync (s)$\downarrow$ & $\Delta_{+2\,\mathrm{s}}\uparrow$ & CLAP$\uparrow$ \\
    \midrule
    \textbf{\ours} & 0.57 & 0.28 & 0.63 & 0.78 & 40.4 & 0.825 & $+$0.470 & 28/40 \\
    \midrule
    Scene text in every branch & 0.57 & 0.23 & 0.62 & 0.80 & 39.6 & 0.770 & $+$0.750 & 23/40 \\
    Placement: moment of the whole mask & 0.50 & 0.42 & 0.67 & 0.85 & 43.5 & 0.755 & $+$0.540 & 28/40 \\
    Placement: whole mask, unit gain & 0.56 & 0.43 & 0.75 & 0.80 & 47.1 & -- & -- & 28/40 \\
    Placement: top 30\% of the mask & 0.34 & 0.36 & 0.56 & 0.75 & 46.0 & -- & -- & 28/40 \\
    Grounded-SAM2 masks instead of attention & 0.55 & 0.36 & 0.67 & 0.60 & 48.4 & 0.770 & $+$0.500 & 28/40 \\
    \bottomrule
  \end{tabular}
  \caption{\textbf{Ablations of \ours for ambisonics} on the 20 test scenes (40 sounding objects), with the metrics of \cref{tab:audio_general}. Placement ablations re-encode the same tracks, so CLAP is unchanged; dashes are not re-measured.}
  \label{tab:audio_abl}
\end{table*}

\begin{figure*}[t]
  \centering
  \includegraphics[width=\textwidth]{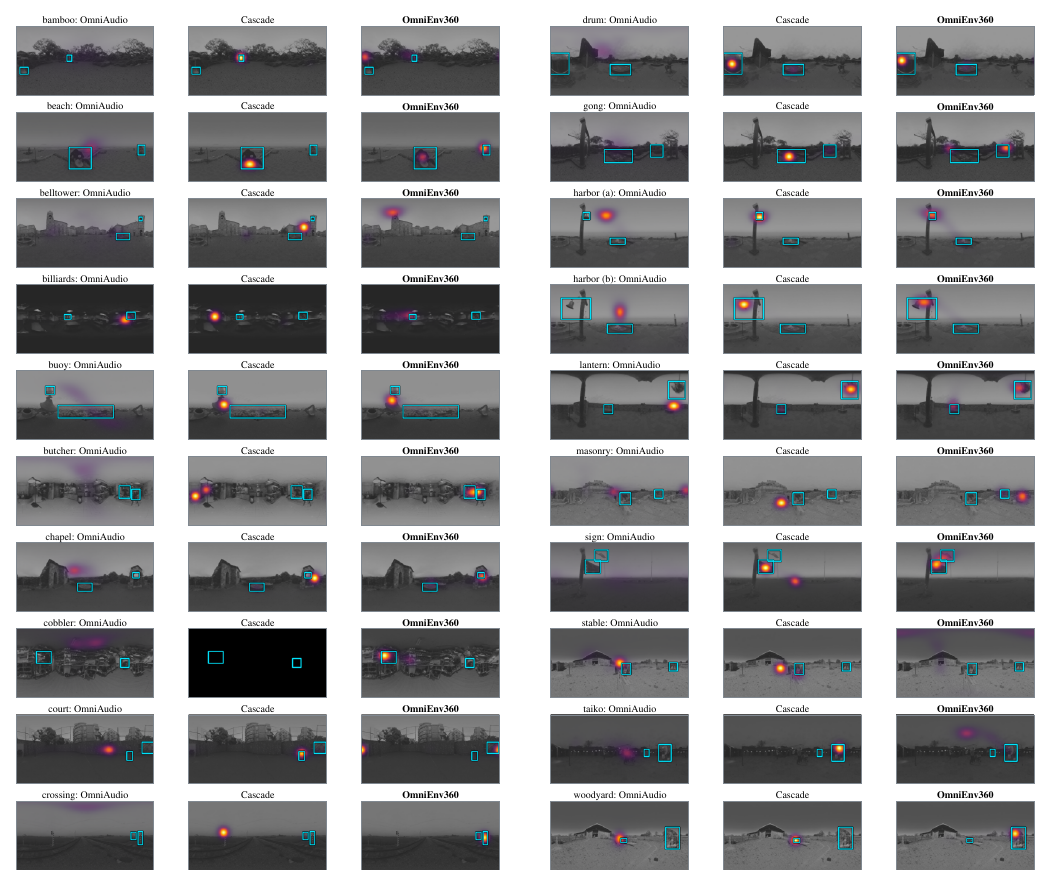}
  \caption{\textbf{Directional energy of the generated FOA on all 20 impact scenes}, for OmniAudio, the cascade and \ours (200--8000\,Hz, whole 5\,s clip), with one color scale per scene; cyan boxes mark the annotated sounding objects.}
  \label{fig:energy_all}
\end{figure*}

\paragraph{Direction.}
Under the protocol of OmniAudio, on the impact scenes \ours has the lowest mean azimuth and angular error (\cref{tab:audio}) and is more accurate than OmniAudio on its own metric ($\Delta$Angular 0.49 vs.\ 0.88), although OmniAudio receives our generated 360\textdegree{} video as input.
Its margin over the cascade is smaller ($\Delta$Angular 0.49 vs.\ 0.60).
The cascade is very accurate when Grounded-SAM2 selects the sounding instance and far off when it selects another one: its angular error exceeds 60\textdegree{} in 3 of 19 scenes, against 2 of 20 for \ours, and is below 20\textdegree{} in 8 scenes, against 11.
On the test scenes (\cref{tab:audio_general}), \ours has the lowest mean error on all three direction metrics ($\Delta$Angular 0.63 against 0.98 for OmniAudio and 0.76 for the cascade); the cascade exceeds 60\textdegree{} in 5 of 20 scenes against 2 for \ours, and the two are within 20\textdegree{} in a similar number of scenes (8 and 7).

\paragraph{Objects.}
At the object level on the impact scenes, \ours is more accurate than OmniAudio (38.0\textdegree{} vs.\ 64.2\textdegree) and detects more of the sounding objects (0.75 vs.\ 0.53; 17 vs.\ 8 objects detected by one method only).
Against the cascade it detects more objects (0.75 vs.\ 0.55; 11 vs.\ 3) with a lower error (38.0\textdegree{} vs.\ 51.4\textdegree).
On the test scenes (\cref{tab:audio_general}), \ours is more accurate than OmniAudio (40.4\textdegree{} vs.\ 68.6\textdegree) and detects more of the sounding objects (0.78 vs.\ 0.53).
Against the cascade it detects more objects (0.78 vs.\ 0.65; 11 vs.\ 6 objects detected by one method only) with a slightly lower error (40.4\textdegree{} vs.\ 47.7\textdegree).
The remaining analyses in this paragraph use the test scenes.
The placement matters less than the masks.
The direction given to the encoder by the moment of the whole mask lies a median 39\textdegree{} from the object, against 15.4\textdegree{} for the peak of the same masks, so we anchor the placement at the peak (\cref{sec:foa}).
This changes the metrics little against the moment of the whole mask (DoA 40.4\textdegree{} vs.\ 43.5\textdegree; Det.\ 0.78 vs.\ 0.85; DeSync 0.825 vs.\ 0.755\,s); detected objects are placed closer (26.0\textdegree{} vs.\ 35.3\textdegree, descriptive since the detected sets differ) and fewer objects are detected.
We adopt it because localization and placement then share one readout, not because it scores better; the choice was made on these 20 scenes, under a rule fixed before re-encoding.
A larger cap of 45\textdegree{} or a single peak cell, computed as sensitivity checks, give DoA 45.9\textdegree{} and 38.9\textdegree{} and Det.\ 0.70 and 0.78.
A unit-gain source at the moment of the whole mask changes the metrics little (\cref{tab:audio_abl}).
The top 30\% of the mask lowers the azimuth error of the dominant direction ($\Delta_{\mathrm{abs}}\theta$ 0.34 vs.\ 0.57) and changes the other metrics little.
Replacing the attention masks inside the same branches by the top-scoring Grounded-SAM2 masks, the selection of the cascade, keeps the synchronization but places the objects less accurately ($\Delta$Angular 0.67 vs.\ 0.63, DoA 48.4\textdegree{} vs.\ 40.4\textdegree, Det.\ 0.60 vs.\ 0.78, DeSync 0.770 vs.\ 0.825\,s, $\Delta_{+2\,\mathrm{s}}$ 0.500 vs.\ 0.470\,s, CLAP 28/40 for both), although these masks cover far fewer video tokens (median 7 vs.\ 93 cells per latent frame), and it shows the per-scene pattern of the cascade, with an angular error above 70\textdegree{} in 5 scenes against 2.
The timing thus comes from the branches rather than from the mask source, and the lower localization error of the attention masks (\cref{tab:loc}) carries over to the FOA, without an external model.
Giving every branch the scene text assigns fewer tracks to their own sound sentence (CLAP 23/40 vs.\ 28/40 with the same masks; 5 objects lost and none gained) but makes the audio respond more to a shift of the video ($\Delta_{+2\,\mathrm{s}}$ 0.750 vs.\ 0.470\,s); the other metrics change little.
We use one sound sentence per object because it is what gives each track its own content.

\paragraph{Synchronization and semantics.}
On the impact scenes, splitting the audio into objects keeps the DeSync of the native audio (0.785 vs.\ 0.775\,s) and raises its response to a shift ($\Delta_{+2\,\mathrm{s}}$ 0.755 vs.\ 0.555\,s).
Advancing the video by 2\,s raises the DeSync of \ours by 0.755\,s, against 0.150\,s for the cascade and $-$0.005\,s for OmniAudio; the DeSync of \ours is lower than that of OmniAudio (0.785 vs.\ 1.215\,s) and of the cascade (0.995\,s).
\ours and the cascade match their sound sentences about equally often (36/40 vs.\ 37/40, 2 vs.\ 3 objects decided by one method only).

On the test scenes (\cref{tab:audio_general}), splitting the audio into objects slightly worsens the synchronization of the native audio (DeSync 0.825 vs.\ 0.705\,s; $\Delta_{+2\,\mathrm{s}}$ 0.470 vs.\ 0.655\,s).
Advancing the video by 2\,s raises the DeSync of \ours by 0.470\,s, against none for the cascade ($-$0.005\,s) and 0.205\,s for OmniAudio; its DeSync is lower than that of both (0.825 vs.\ 1.035 and 1.020\,s).
The difference lies in the 9 scenes with visible, repeated impacts (18 objects), where there are events to follow: the response of \ours is 0.944\,s against 0.167\,s for the cascade and 0.189\,s for OmniAudio, while on the ambient scenes no method responds clearly (0.082, $-$0.145 and 0.218\,s).
The cascade matches its sound sentences more often (38/40 vs.\ 28/40), as expected from a dedicated video-to-audio model that generates each object from its own crop.

\paragraph{What V2A and the mask contribute.}
\Cref{tab:v2a} changes only what the V2A attention of each branch reads.
Without V2A, the object tracks lose the timing of the video on the 9 scenes in which at least one object makes visible, repeated impacts: the response to a 2\,s advance of the video falls from 0.944 to $-$0.122\,s, DeSync rises from 0.533 to 1.122\,s and the audio--video similarity falls (IB 0.188 vs.\ 0.096).
On the 11 ambient scenes, to whose advance \ours itself responds little (0.08\,s), removing V2A changes DeSync and IB less, so over all 20 scenes the differences are smaller (DeSync 0.825 vs.\ 1.010\,s; $\Delta_{+2\,\mathrm{s}}$ 0.470 vs.\ 0.225\,s).
Which video tokens V2A reads changes synchronization little over all objects: reading all tokens or the other object's mask stays close to \ours on DeSync, $\Delta_{+2\,\mathrm{s}}$ and IB (\cref{tab:v2a}), although on the impact scenes the other object's mask lowers IB (0.188 vs.\ 0.134).
The mask instead decides \emph{whose} sound a track carries.
When every branch reads the whole frame, the two object tracks of a scene become more alike ($r$ 0.43 vs.\ 0.54); when a branch reads the other object's mask, its track moves away from its own sound sentence (margin 0.145 vs.\ 0.087; 0.109 vs.\ 0.050 on the impact scenes).
Without V2A the margin and the correlation change little: the tracks still follow their text, but no longer the video.
Only the own mask keeps the timing of the video and the identity and separation of the objects together.

\paragraph{Looping 360\textdegree{} video.}
\Cref{tab:video} compares the video of \ours with 360\textdegree{} generators.
SpheRoPE and SpheRoPE with a Mobius-style latent shift use the same backbone and spherical embedding as \ours, so they isolate the loop.

\paragraph{Loop.}
\ours has the smallest loop boundary of all methods on all three measures (first/last MSE 2.9 against 48--221, Loop-C 0.994 against 0.957--0.984, RMS change 1.75 against 6.5--13.6 gray levels; smaller in 19 or 20 of 20 scenes).
Neither SpheRoPE nor PanoWan loops.
Shifting the video latent closes much of the boundary of SpheRoPE (MSE 221 to 48), but it remains nearly four times larger than ours in RMS; the rest is closed by the periodic decoders and upsampler of \ours (\cref{tab:loop_abl}).
\ours also moves less than the other methods (0.39 vs.\ 0.88\,px/s for SpheRoPE), and a still video loops more easily.
After compensating motion with optical flow, its boundary is still close to an ordinary frame pair (ratio 1.63), while the ratios of SpheRoPE, SpheRoPE with shift and PanoWan are 2.3--3.8 times larger.
In a log-linear regression on motion with scene effects, their boundaries remain 2.1--3.6 times larger than ours at equal motion, although the motion ranges of the methods barely overlap.
DynamicScaler reaches the same flow-compensated ratio (1.64), but only because its ordinary frame-to-frame change is four times larger, from flicker as its windows shift; its absolute boundary is larger than ours on every scene.
The lower motion of \ours is a cost, which we discuss in \cref{sec:limits}.

\paragraph{Panorama and quality.}
At the longitude seam, \ours is better than DynamicScaler (1.77 vs.\ 2.76) and PanoWan (2.19); SpheRoPE, which shares our circular decoding, is slightly better (1.46).
\ours has the highest subject and background consistency and motion smoothness of all methods.
Its aesthetic quality is close to the baselines (0.537 against 0.547--0.571), but its imaging quality is lower than that of SpheRoPE (60.5 vs.\ 65.3) and of PanoWan (69.1).